\documentclass{article}

\usepackage{amssymb}
\usepackage{amsmath}
\usepackage{authblk}
\usepackage{amsthm}
\usepackage[dvipsnames]{xcolor}
\usepackage{stmaryrd}
\usepackage{booktabs}
\usepackage{algorithm}
\usepackage{url}
\usepackage{algpseudocode}
\usepackage{comment}
\usepackage{todonotes}

\usepackage{xcolor}
\usepackage{subfig}
\usepackage{flushend}

\newcommand{\note}[1]{}

\newtheorem{definition}{Definition}

\title{Towards a new topological stopping criterion for Neural Networks using Ricci Flow: \\ The Gap Rule}

\author[1]{Alexandre Caro (acaro@uth.gr)}
\author[1]{Spiros Georgakopoulos}
\affil[1]{{Department of Mathematics, University of Thessaly}, 
            {3rd km. Old National Road Lamia-Athens}, 
            {Lamia},
            {35100}, 
            {Greece}}

\author[2]{Sotiris Tasoulis}
\author[2]{Vassilis Plagianakos}

\affil[2]{{Department of Computer Science and Biomedical Informatics, University of Thessaly},
            {Lamia},
            {35100}, 
            {Greece}}

\begin{document}
\maketitle
\begin{abstract}

Knowing when to stop the training of a neural network is an important problem in deep learning. Most early stopping methods use only loss-related metrics for the optimal stopping of a neural network. We introduce the Gap Rule, a topologically-grounded early stopping criterion for neural network training utilizing the stabilization of the Ricci Correlation. The Ricci Correlation is a scalar variable that measures the Pearson Correlation between metric tensors and Ricci curvature tensors of feature manifolds. We analyze how the Ricci Correlation stabilizes and how this stabilization process is a marker of Ricci flow through training time in the feature manifolds of a neural network. We benchmark the Gap Rule with loss-related stopping criteria such as Early Stopping and Correlation-Driven Stopping Criterion (CDSC) for the MNIST, Fashion-MNIST, and CIFAR-10 datasets. The Gap Rule achieves competitive performance with these classical methods while at the same time improves the interpretability of neural network training by enabling the visualization of the topological evolution of the feature manifolds through a single scalar variable and revealing the different phases of training. As the Gap Rule method does not need labels as input, but only a sample of test data points, it can potentially be applied on both supervised and unsupervised learning tasks, where data labels are absent, as it is a purely topological stopping criterion.
\end{abstract}

\begin{keywords}
Ricci Flow, Differential Geometry, Topology, Neural Networks, Stopping Criterion.

\end{keywords}

\section{Introduction}

The manifold hypothesis proposed in \cite{Bengio} provides an appropriate representation of data distributions. This hypothesis is considered foundational in Machine and Deep Learning, because it offers an explanation for the strong performance and generalization of Neural Networks (NN) on unknown data. It posits that the support of the data distribution lies on a low-dimensional submanifold embedded in a high-dimensional ambient space. The data manifold is thus assumed to have a lower Intrinsic Dimension (ID) than the ambient space and the ratio between the ID and the Ambient Dimension (AD) can in some cases be numbered in the thousands \cite{Pope21}. For image data, this implies that certain regions of the space of possible configurations for feature vectors concentrate most of the information. As shown in \cite{Bengio}, the support of the probability distribution for many datasets is concentrated on such relatively low-dimensional submanifolds.

The Union of Manifolds hypothesis presented in \cite{Brown22} complements the manifold hypothesis.
This newer hypothesis, which has also been examined for image classification in \cite{brown23}, refines the original claim by stating that, within a given dataset, the different data classes do not lie on a single connected low-dimensional manifold. Instead, they lie on a union of low-dimensional manifolds with distinct topological characteristics and properties, potentially of differing dimensionalities, where each submanifold corresponds to a specific class in the dataset. The Union of Manifolds hypothesis is foundational because it implies that each submanifold has its own topological structure; consequently, the topology of these manifolds can be studied with different variables to gain insight into the intrinsic organization of the data. The training process of a NN is a black box process and the data it treats follows the union of manifolds hypothesis, which motivates the topological approach for visualizing and evaluating the training process.

One major problem is that, to the best of our knowledge, there are few to no techniques of visualization or early stopping methods that are grounded upon the topological change of feature manifolds in a NN and that are based upon a topological scalar criterion like Ricci Correlation. We aim to address this problem by proposing a new stopping criterion that also allows us to visualize the topological evolution of the feature manifolds during training time using the Ricci Correlation. It represents the correlation between the ricci curvature tensor of the edges and the metric tensor of geodesic distances between nodes in the different feature manifolds. As this variable needs the data from all the feature manifolds of the neural network, it gives a unique summary of the topological evolution of feature manifolds of a NN by integrating all this information into a single variable. Our goal is to make the training process more explainable, so that it can be visualized clearly. The better explainability comes from the fact that our work shows that stabilization of Ricci Correlation implies that the model has achieved the maximum of its learning potential, hence the stopping criterion deduced from this process.

This work focuses on the notion of Ricci flow, and the manner in which a Ricci flow is exerted during training on the feature manifolds of NNs. This flow is studied through the evolution and stabilization of the Ricci Correlation across epochs. Our work links the union of manifolds hypothesis with Ricci flow by showing that the feature manifolds of a neural network have co-evolving Ricci curvature and relative geodesic distances, represented by the dynamic behaviour of the Pearson Correlation between them, called the Ricci Correlation, and its evolution through the epochs.

The Ricci flow, introduced by Hamilton in \cite{Hamilton1982}, is the process by which a Riemannian manifold’s metric tensor evolves in time according to the Ricci curvature tensor, progressively smoothing curvature and reducing irregularities. This smoothing process is accompanied by a disentanglement of the disjoint manifolds associated with different classes — consistent with classes being mutually repelled \cite{Brahma16}. A related phenomenon is reported in \cite{kaul19}, where the Ricci curvature is found to be highest at the boundaries between classes and to increase at these boundary regions during training.

The proposed method enables visualization of the topological evolution of training by computing the Ricci Correlation between relative geodesic distance and Forman–Ricci curvature on feature manifolds at selected epochs separated by $R_{gap}$. The proposed Gap Rule stopping criterion facilitates visualization of the training process and clarifies why training ceases from a certain epoch $N_{stop}$ onward. Indeed, stabilization of the Ricci Correlation — used here as a marker of topological stabilization in the evolution of feature manifolds —explains the stopping of NN training at $N_{stop}$. Empirically, the stabilization of the Ricci Correlation is also accompanied by the attainment of minimal validation loss values, indicating that the Gap Rule provides a reliable method for stopping training at an appropriate epoch. The main contributions of this study are summarized as follows:

\begin{itemize}
	\item A new stopping criterion with mathematically grounded interpretability for NN training — the \emph{Gap Rule} — is introduced. 
	\item The \emph{Gap Rule} is compared against the classical Early Stopping criterion \cite{EarlyStopping2012} and the state-of-the-art CDSC method \cite{CDSC} on standard datasets, achieving competitive results.
	\item A comprehensive parameter study of the \emph{Gap Rule} is presented, identifying effective parameter configurations and highlighting settings to avoid.
	\item Improved topological explainability of the training process is provided by explaining stopping behavior and by visualizing training stages via computation of the Ricci Correlation at selected epochs.
	\item The behavior of the Ricci Correlation is illustrated to be indicative of a Ricci-flow–like process on feature manifolds over training time.
\end{itemize}

\section{Related Work}

Numerous previous works concentrate on the topological properties of NN learning. Indeed, from the union of manifolds hypothesis \cite{Brown22} one can deduce that NN training uses input data that lie on a given manifold and that this geometrical structure has defining properties that permit its identification. The fact that most of the distribution of the different classes lie on low-dimensional submanifolds with a relatively low ID explains the efficiency of these networks. They do not have to identify and topologically simplify a manifold whose dimensionality is equal to the AD. They have to transform a manifold that is in fact of far lower dimensionality as demonstrated in \cite{ansuini19}. It is shown there that the NN transforms the data manifold by changing the ID of the space it lies upon in a very specific way through its layers, following a hunchback-shaped curve. The ID first increases until approximately the middle layer of the NN and then decreases in the following layers. The value of the ID at the final hidden layer is shown to be very important in defining the ability of the network to generalize well to unknown test data \cite{ansuini19}.

Other authors \cite{naitzat20} showed that interesting topological properties change as well in the feature manifolds through the layers. They have demonstrated a progressive reduction of the Betti numbers of the data manifold through the layers. The term Betti number was proposed in \cite{Poincare1895} and it describes the k-dimensional holes in a topological surface. Informally, it is the maximum number of cuts that can be made without separating a surface into two separate pieces \cite{Gardner1984}. The deeper the network, the more evenly the topological change was distributed across layers \cite{naitzat20}. For the synthetic datasets they used, the Betti numbers $\beta_i$ nearly always converged to 0, for all positive integers $i$ and $\beta_0$ (the number of connected components of the manifold) converged to 1.

Prior works in differential geometry have shown that different topological properties evolve during the learning of a data manifold in a NN. Kaul et al. \cite{kaul19} have shown that NNs can estimate and transform the Ricci curvature of the manifolds that support the data, with the curvature being maximal at the boundaries of the given classes that the network learns to distinguish. These authors show as well that the Ricci curvature increases through the layers of the CNNs ~\cite{lecun95, sermanet2012}.  CNNs are architectures that extract different feature patterns at different depths and layers. They capture the most basic patterns that decompose the data at the first layers like edges and color blobs. Then, they capture more complex patterns that really separate the different visual classes at the end layers, as can be seen in \cite{ConvNetVisual,ConvNetsZF}. Kaul et al. \cite{kaul19} indicate that the networks increase the curvature at the boundaries of the different data manifolds if they are not linearly separable and also showed that the Ricci curvature on average increases through the layers.

Another aspect of differential geometry is the Ricci Flow. \cite{baptista2024} showed that NNs exert a global Ricci network flow on the data manifold and feature manifolds through the layers. A visualization of feature manifolds is provided in \cite{MDAManifoldLearning}.  The modelization of the different data and feature manifolds is done through a k-Nearest Neighbors (k-NN) graph. They show that the relation between the relative geodesic distance between points of the feature manifolds and the Forman-Ricci curvature of the edges of the different feature graphs change through the layers and calculate the Ricci Correlation once at the end of the training to estimate the global Ricci network flow exerted by the network. Additionally, they study the evolution of the feature manifolds through the layers with the Ricci correlation. Our work differs from \cite{baptista2024} in that we analyze the behavior of the Ricci Correlation through training time, show that this is an indicator of Ricci flow in feature manifolds through training time and deduce from that the proposed topological stopping criterion.

The technique of modeling non linear manifolds that is presented in \cite{baptista2024} permits us to correctly approximate the discrete version of the Ricci curvature. As in \cite{baptista2024}, we choose to use the Forman-Ricci curvature as defined in \cite{Forman2003} to compute the Ricci curvature of the k-NN feature graphs $\mathcal{G}_n^l$ and the k-NN data graph $\mathcal{G}^0$ because the computational complexity of this calculation is in $O(1)$ for every edge when under certain assumptions \cite{Forman2003}. A Ricci Flow process happens through the layers of the NN and a regularization process of the curvature of the feature manifolds happens through the layers by the smoothing of the regions of high curvature and the expansion of the regions of negative curvature. This contributes to the separation and the disentanglement of the NN's affiliated class manifolds. This disentanglement process is clearly demonstrated in ~\cite{Brahma16} as well. The different class manifolds are consequently separated by a process of Ricci Flow through the layers.

Previous works in \cite{ an2024convergencestochasticgradientdescent, mertikopoulos2020sureconvergencestochasticgradient, weissmann2025sureconvergenceratesstochastic} have demonstrated that under certain conditions the parameter matrix $\theta_n$, at epoch $n$, stabilizes towards a local optimum $\mathcal{\theta}^*$ in the parameter space during the Stochastic Gradient Descent (SGD) \cite{Rumelhart1986LearningRB} algorithm. These results show a process of stabilization of the parameter matrix $\theta_n$ through training and can be used to show that topological variables like the Ricci Correlation that use $\theta_n$ as input might stabilize as well.

Additionally, different early stopping criteria were proposed in the literature. They mainly use the training loss and the validation loss in their analysis to decide when the training of a NN has to stop. The two main techniques that we benchmark with our method are the Early Stopping \cite{EarlyStopping2012} and Correlation-Driven Stopping Criterion (CDSC) described in \cite{CDSC}. The first one is classical, whereas the second one is recent and can be considered as being state of the art. The classical Early Stopping criterion measures how many consecutive epochs have not seen an improvement for a given metric, like the validation loss, and stops the training when there was no improvement for more than a pre-defined number of epochs. The CDSC method stops the training process when the rolling Pearson Correlation between training and validation loss decreases below a pre-defined threshold.

\section{Background}

In this section, we will describe the main concepts that are necessary for this article. We will begin by defining Riemannian geometry concepts like Manifolds and Ricci Flow, and then focus on Forman-Ricci curvature.

\subsection{Manifolds}

The definition of a manifold is central to this study, as the transformation of these structures by a NN is examined through a discretized form of the Ricci flow. The fundamentals of the Ricci flow are defined within a continuous and Riemannian context~\cite{Hamilton1982}.

A manifold $\mathcal{M}$ is a topological space in $\mathbb{R}^n$ that is both Hausdorff and second countable. The Hausdorff property ensures that any two distinct points of $\mathcal{M}$ possess disjoint neighborhoods. Second countability implies the existence of a countable basis of open sets such that every open subset of $\mathcal{M}$ can be expressed as their union \cite{Lee2002IntroductionTS}. Locally, a manifold is homeomorphic to Euclidean space, meaning that for every open set $U \subseteq \mathcal{M}$, a continuous and bijective mapping $\phi$ exists to an open set $V \subseteq \mathbb{R}^n$.

A manifold is reconstructed through an atlas of charts, represented by an indexed set $(U_{i}, \phi_{i})_{i\in I}$, where $\phi_i$ are homeomorphisms mapping open subsets of $\mathcal{M}$ to open subsets of $\mathbb{R}^n$. A smooth manifold is defined as an $n$-manifold where, for every pair of charts, the transition map is a diffeomorphism. A Riemannian manifold $(\mathcal{M}, g)$ is further characterized by a smooth, positive-definite inner product $g_p$ at each point $p \in \mathcal{M}$, which is known as the Riemannian metric.

\subsection{Ricci Flow}

The Ricci flow in a manifold describes how the metric tensor evolves in time through a quantity named the Ricci curvature tensor. The Ricci curvature tensor is central to our analysis, because it quantifies the nature of the changes that happen at the boundary of a manifold. The regions that have positive curvature contract and the regions that have negative curvature expand \cite{Ni19Community}. Thus, we can say NNs apply the same principles with the data manifolds that they disentangle ~\cite{baptista2024, Brahma16}. Furthermore, the Ricci curvature is maximal at the decision boundary between two class manifolds, and it increases through the training \cite{kaul19}.

Hence the following definition of Ricci flow: considering a Riemannian manifold $(\mathcal{M}, g) $ and a Ricci curvature tensor Ric, the Ricci flow is a Partial Differential Equation (PDE) of the form:

\begin{equation}
    \label{eq:PDE Ricci Flow}
    \frac{\partial}{\partial t}g(t)=-2 Ric(g(t)), \text{ with } 
    g(0)=g_0.
\end{equation}

This process is interpreted as a heat equation that "averages out" the curvature and makes the data manifold as round and regular as possible~\cite{Hamilton1982}. Through equation \eqref{eq:PDE Ricci Flow}, it can be observed that the curvature in the data manifold tends to equalize itself and hence converge to a certain value. This equalization of the curvature transforms it into a hypersphere through the layers~\cite{Hamilton1982, naitzat20}. 

\subsection{The Forman-Ricci curvature}

The Forman-Ricci curvature is the discretized version of the Ricci curvature tensor and its computation can be done in $O(1)$ complexity \cite{Forman2003}. It follows from a discretization process of a data manifold, where manifolds are sampled and estimated using graphs. The use of simplicial complexes permits \cite{Forman2003} to define a new form of curvature, the Forman-Ricci curvature, in the case of edges. This form of curvature approximates the continuous version in the case of graphs. 

Like in \cite{baptista2024}, Forman's method is selected for this work because it permits the computation of curvature of graphs that represent high-dimensional data manifolds without projecting the data in a lower-dimensional subspace. Computations are done on the graph of the data in the embedding space and in the different feature spaces as well.

In the general framework, in a graph $G(V, E)$ with V vertices and E edges, the computation of the Forman-Ricci curvature \cite{Forman2003} depends upon the value of the weights of nodes $(W_i)_{i\in V}$ and weights $(\omega_{e=(i,j)})_{e\in E}$ of edges $(e_j)_{j\in E}$:

\begin{equation}
    \label{eq:Forman-Ricci curvature}
    \mathcal{R}_G(i, j) = W_i + W_j - \omega_{i, j}\left(\sum\limits_{k \in \mathcal{N}(i)\textbackslash \{j\}} \frac{\sqrt{\omega_{ij}.\omega_{ik}}}{W_i} + \sum\limits_{k \in \mathcal{N}(j)\textbackslash \{i\}} \frac{\sqrt{\omega_{ij}.\omega_{jk}}}{W_j}\right)
\end{equation}

The k-NN graphs used in this work are unweighted. For an unweighted graph, inspired by \cite{baptista2024}, we set all the node weights $W_i=W_j=1$ and edge weights $\omega_{ij}=\omega_{ik}=\omega_{kj}=1$. It brings us to a simpler curvature formula:

\begin{equation}
    \mathcal{R}_G(i, j) = 4 - deg(i) - deg(j)
\end{equation}

These concepts are crucial because the calculations of the Ricci Correlation are done on the feature graphs of the NN. These feature graphs are a sampled and discretized version of the feature manifolds where the Ricci Flow process occurs.  

\section{Methodology}

The proposed methodology leverages the topological evolution of feature manifolds during NN training, formulating a novel topological stopping criterion. As a network converges towards a local optimum, a disentanglement and regularization occurs in the associated manifolds structure analogous to a Ricci flow. To quantify this process, a discrete framework is utilized to monitor the stabilization of the relationship between manifold curvature and geodesic distances. In the following subsections, the construction of graph-based manifold approximations is presented and the formulation of the Gap Rule as a novel topological stopping criterion is established.

\subsection{Stabilization through training epochs of the Ricci Correlation}

In the present work, a $k$-NN graph is created for every feature manifold, while the data manifold is constructed by a sample from the set of test points, denoted $X_{test\_sampled}$, with size $N_{sample}$. A uniform sampling process is utilized to select these points at random from the complete test set at the beginning of the training process, and this sample remains the same until the end of the training. These $k$-NN graphs are used to sample the data and the feature manifolds in a discretized manner. At each layer $l$ and epoch $n$, the data manifold is transformed into a new Riemannian manifold $(\mathcal{M}_n^l, g_n^l)$ represented in another embedding dimension corresponding to the number of neurons in the given layer, that corresponds to the feature manifold of layer $l$ at epoch $n$. 

The discrete equivalent of this transformed manifold $\mathcal{M}_n^l$ is denoted as the graph $\mathcal{G}_n^l(X_{test\_sampled})=(V_n^l,E_n^l)$. $V_n^l$ represents the changing nodes of the sampled points that constitute the feature manifolds at layer $l$ and epoch $n$. $E_n^l$ is the set of edges in the $k$-NN graph constructed with $V_n^l$, with fixed $k$. $\mathcal{G}_n^l(X_{test\_sampled})=(V_n^l,E_n^l)$ is therefore the $k$-NN graph that models the feature manifold at layer $l$ and epoch $n$ in the discrete framework.

The input data graph, denoted as $\mathcal{G}^0=(V^0, E^0)$, is established using the $X_{test\_sampled}$ points within the ambient space of dimension $D$. This graph is constructed using $V^0$ as the set of randomly sampled points and $E^0$ as the set of edges determined by the $k$-NN algorithm. By definition, the topology of $\mathcal{G}^0$ remains invariant throughout the training process since the points are selected randomly once at the beginning of the training process.

When we set all the nodes and edges weights to one in equation \eqref{eq:Forman-Ricci curvature} the Forman-Ricci curvature becomes the simplified form, with $(u, v)\in \mathcal{G}^0$,

\begin{equation}
    \label{eq:Simplfied Forman}
    \mathcal{R}_n^l(z_n^l(u), z_n^l(v)) = 4 - deg(z_n^l(u)) - deg(z_n^l(v)),
\end{equation}
where $deg(z_n^l(u))$ represents the degree of the node $z_n^l(u)$ within the feature graph $\mathcal{G}_n^l(V_n^l, E_n^l)$, which serves as the discrete model for the feature manifold $\mathcal{M}_n^l$. The term $z_n^l(u)$ denotes the activation function values at layer $l$ for a specific input point $u \in V^0$. Consequently, the $a_n^l = (z_n^l(u))_{u \in V^0}$ is utilized to compute the Ricci Correlation at epoch $n$. The latent variable $z_n^l$ is representing the transformation from the original data manifold $\mathcal{M}^0$ to the point configurations within the feature manifold $\mathcal{M}_n^l$ at a given layer $l$ and epoch $n$.

\begin{figure*}[h!]
	\centering
	\includegraphics[width=1\linewidth]{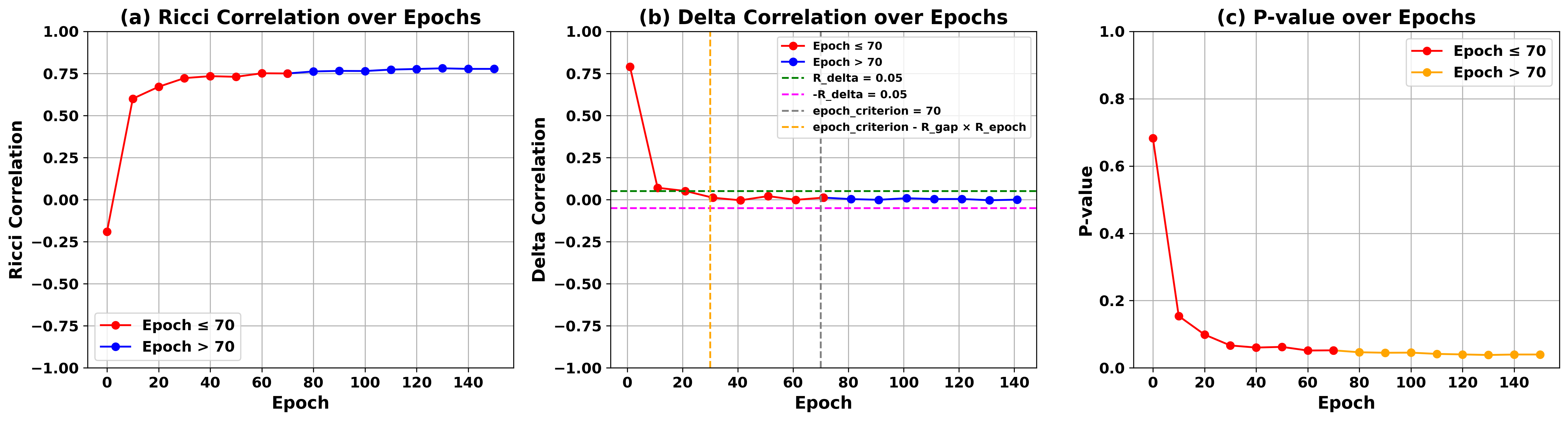}
	\caption{Evolution of the (a) Ricci Correlation, (b) Delta Correlation and (c) P-value from epoch 1 to 150 for the MNIST Dataset. For the Ricci Correlation (a), the transition from dynamic evolution (red) to stabilization (blue) indicates that the topological changes tend to be negligible. Regarding the Delta Correlation (b), the stopping condition is met when variations remain below $R_{delta}$ (dashed line). On (c) the stabilization of (a) and (b) coincides with minimal p-values.}
	\label{fig:Ricci_Corr_delta_corr_pval_MNIST}
\end{figure*}

\begin{figure*}[h!]
	\centering
	\includegraphics[width=1\linewidth]{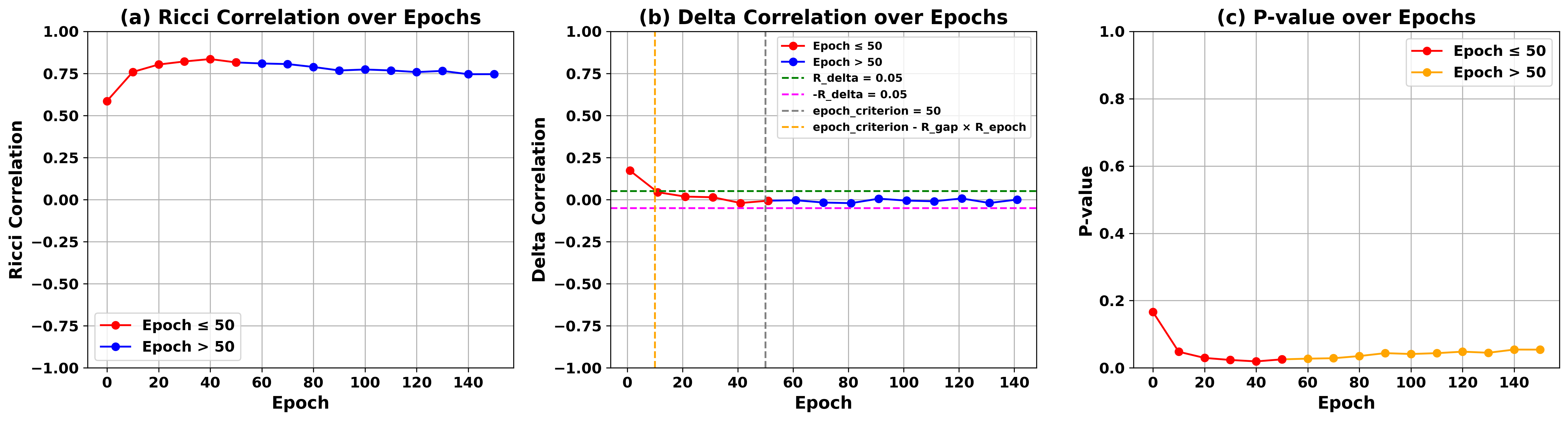}
	\caption{Evolution of the (a) Ricci Correlation, (b) Delta Correlation and (c) P-value from epoch 1 to 150 for the Fashion-MNIST Dataset. For the Ricci Correlation (a), the transition from dynamic evolution (red) to stabilization (blue) indicates that the topological changes tend to be negligible. Regarding the Delta Correlation (b), the stopping condition is met when variations remain below $R_{delta}$ (dashed line). On (c) the stabilization of (a) and (b) coincides with minimal p-values. The criterion makes the training stop when p-values are minimal before the beginning of overfitting.}
	\label{fig:Ricci_Corr_delta_corr_pval_Fashion-MNIST}
\end{figure*}

\begin{figure*}[h!]
	\centering
	\includegraphics[width=1\linewidth]{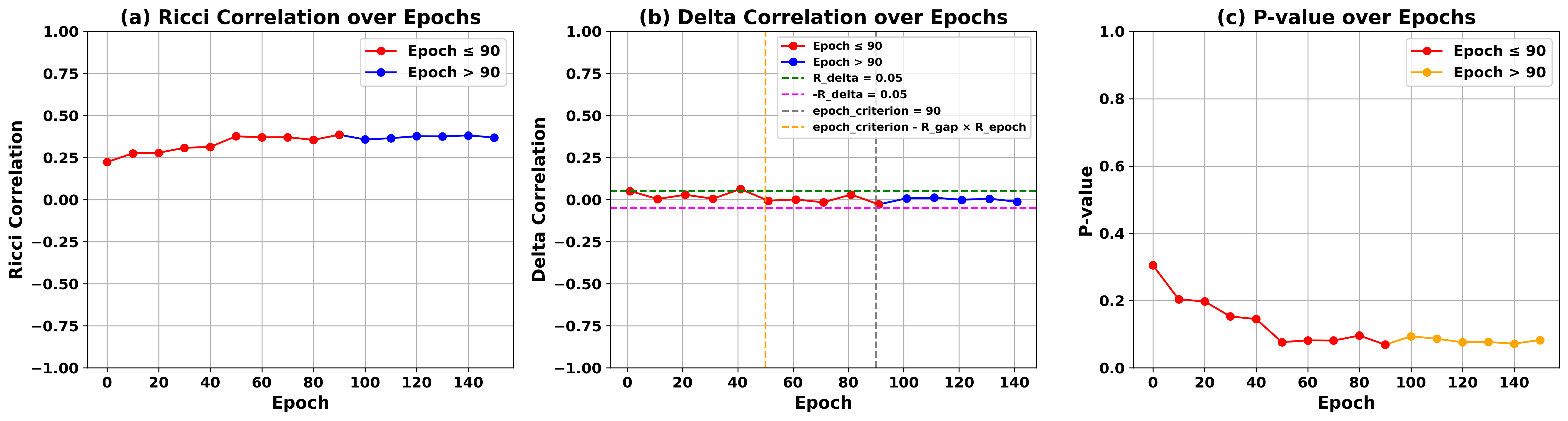}
	\caption{Evolution of the (a) Ricci Correlation, (b) Delta Correlation and (c) P-value from epoch 1 to 150 for the CIFAR-10 Dataset. For the Ricci Correlation (a), the transition from dynamic evolution (red) to stabilization (blue) indicates that the topological changes tend to be negligible. Regarding the Delta Correlation (b), the stopping condition is met when variations remain below $R_{delta}$ (dashed line). On (c) the stabilization of (a) and (b) coincides with minimal p-values. The criterion makes the training stop when p-values are minimal before the beginning of overfitting.}
	\label{fig:Ricci_Corr_delta_corr_pval_CIFAR-10}
\end{figure*}

It is observed on Figures \ref{fig:Ricci_Corr_delta_corr_pval_MNIST}(a), \ref{fig:Ricci_Corr_delta_corr_pval_Fashion-MNIST}(a) and \ref{fig:Ricci_Corr_delta_corr_pval_CIFAR-10}(a) that the Ricci Correlation has a rapid evolution during the initial stages of training, changing towards a significantly slower rate of change as the process reaches a state of near-convergence. 
Training time is represented by the index $n \in \mathbb{N}$, which corresponds to the number of completed training epochs. This observed stabilization process of the Ricci Correlation aligns with and supports existing literature demonstrating the convergence of the weight matrices toward a compact open neighborhood in the parameter space during stochastic gradient descent~\cite{an2024convergencestochasticgradientdescent, mertikopoulos2020sureconvergencestochasticgradient, weissmann2025sureconvergenceratesstochastic}.

According to Baptista et al. \cite{baptista2024}, the Ricci flow between two layers, layer $l$ and $l+1$, is the degree of change between the metric tensor $g_n^l$ of the feature manifold $\mathcal{M}_n^l$ and $g_{n}^{l+1}$, the metric tensor of the $\mathcal{M}_{n}^{l+1}$ feature manifold. It can be represented by the equation:

\begin{equation}
    \label{eq:Ricci_flow}
    g_{n}^{l+1} - g_n^l = -\alpha Ric(g_n^l),
\end{equation}
where $Ric(g_n^l)$ is the Ricci curvature tensor that corresponds to the feature manifold at layer $l$, $\mathcal{M}_n^l$. It is calculated by summing the curvature of all the edges that constitute the feature graph $\mathcal{G}_n^l$. Hence,

\begin{equation}
    \label{eq:Ricci Tensor}
    Ric(g_n^l)=\sum_{(i, j)\in E_n^l} \mathcal{R}_n^l(i, j).
\end{equation}

The metric tensor $g_n^l$ is calculated by summing the geodesic distance between each pair of points $z_n^l(u)$ of the feature graph $\mathcal{G}_n^l(V_n^l, E_n^l)$. Here, $V^0$ denotes the input data graph, that is the original input graph that does not change topologically through the layers.

\begin{equation}
    \label{eq:geodesic_distance}
    g_n^l=\sum_{u,v \in V^0}  \gamma(z_n^l(u), z_n^l(v)).
\end{equation}

Equation \eqref{eq:Ricci_flow} shows that the difference between the geodesic distances of feature graphs at layer $l+1$ and layer $l$ and the total curvature of the graph at layer $l$ are connected, for a given epoch $n$ of training. Therefore there is a relation between the expansion/contraction of the feature manifold at layer $l$ and its curvature on the same layer.

We denote $\eta_n^l = g_n^{l+1} - g_n^{l}$ the difference between the geodesic distances between feature manifolds $\mathcal{M}_n^{l+1}$ and $\mathcal{M}_n^l$.  
From the Pearson Correlation Coefficient \cite{Pearson1896} between $\eta_n$ and $Ric(g_n)$ the Ricci Correlation is calculated.

\begin{definition}[Ricci Correlation]
    The Ricci Correlation at epoch $n$ is defined as such:
    \begin{equation}
        \label{eq:Ricci Correlation complete}
        \rho_n = \frac{Cov(\eta_n, Ric(g_n))}{\sqrt{Var(\eta_n)}*\sqrt{Var(Ric(g_n)}},
    \end{equation}
\end{definition}
\noindent where $\eta_n$ is a vector that represents $(\eta_n^l)_{l\in \llbracket1,L-1 \rrbracket}$ and $Ric(g_n)$ is the vector of the $(Ric(g_n^l))_{l\in \llbracket1,L-1 \rrbracket}$ and represents the different values of these variables through the layers.

We therefore have the detailed definition for $\rho_n$ deduced from \cite{baptista2024} that expresses $Cov(\eta_n, Ric(g_n))$ and $Var(\eta_n), Var(Ric(g_n))$ that follows from the equivalent equation \eqref{eq:Ricci Correlation complete}:

\begin{equation}
    \label{eq:Ricci Correlation n}
    \rho_n = \frac{\sum_{l=1}^{L-1} (\eta_n^l-\bar{\eta}_n)(Ric(g_n^{l}) - \bar{Ric}_n)}{\sqrt{\sum_{l=1}^{L-1}(\eta_n^l-\bar{\eta}_n)^2}\sqrt{\sum_{l=1}^{L-1}(Ric(g_n^l) - \bar{Ric}_n)^2}},
\end{equation}
where the average geodesic distance between every layer $l$ at epoch $n$ is:

\begin{equation}
    \bar{\eta}_n=\frac{1}{L-1} \sum_{l=1}^{L-1}\eta_n^l,
\end{equation}
and the average Ricci curvature of the NN through the layers at epoch $n$ is:

\begin{equation}
    \bar{Ric}_n = \frac{1}{L-1} \sum_{l=1}^{L-1} Ric(g_n^l).
\end{equation}

\subsection{The Gap Rule for early stopping}

To establish the Gap Rule we need to define the concept of Delta Correlation. It is the variable of the criterion that depends upon the parameter $R_{gap}\in \mathbb{N}$. The parameter $R_{gap}$ is defined as the length of the  interval epochs  between epochs where the Ricci Correlation is calculated.

\begin{definition}[Delta Correlation]
    The Delta Correlation is the difference between the calculated value of the Ricci Correlation at epoch $n$ and at epoch $n+R_{gap}$, with $n$ a multiple of $R_{gap}$, $R_{gap} \mid n$:

    \begin{equation}
    \label{eq:Delta Correlation}
        \Delta \rho_{n/R_{gap}} = \rho_{n+R_{gap}} - \rho_n.
    \end{equation}

    The Delta Correlation vector contains all the different values of $\Delta\rho_{n/R_{gap}}$ and is a vector of size $\frac{n}{R_{gap}}$ with $R_{gap}\geq 2$.
    
\end{definition}

The Ricci Correlation is computed at intervals determined by $R_{gap}$. Let $R_{epoch}$ determine the required number of consecutive intervals of size $R_{gap}$ that must satisfy the stabilization criterion to stop the training process. The threshold for this criterion is established by $R_{delta}$, representing the maximum allowable variation in the Delta Correlation ($\Delta \rho$) across each of the $R_{epoch}$ intervals.

\begin{algorithm}[t]
	\caption{The Gap Rule}
	\label{alg:Algo Gap Rule}
	
	\begin{algorithmic}[1]
		\Require
		Input Parameters: $N_{epoch}, R_{epoch}, R_{delta}, R_{gap}$, $N_{sample}$, $k$, $X_{test}\in\mathbb{R}^{N\times L}$
		
		\Ensure $N_{stop}, Acc_{stop}, Loss_{stop}$ \\
		
		$X_{test\_sampled}=random\_uniform(X_{test}, N_{sample})$
		
		\For{$n \gets 0$ \textbf{to} $N_{epoch}$}
		\State $Model_n \gets train(Model_{n-1})$
		\If{$n \bmod R_{gap} == 0$}
		\State $activations_n \gets Model_n.predict(X_{test\_sampled})$
		\State $FR_n \gets Ric(activations_n)$ \Comment{eq. \eqref{eq:Ricci Tensor}}
		\State $GD_n \gets g(activations_n)$ \Comment{eq. \eqref{eq:geodesic_distance}}
		\State $\rho_n \gets Pearson\_Correlation(FR_n, GD_n)$ \Comment{eq. \eqref{eq:Ricci Correlation n}}
		\State $i \gets n/R_{gap}$ 
		\State $\Delta\rho_i \gets \lvert \rho_n - \rho_{n-R_{gap}}\rvert$ \Comment{eq. \eqref{eq:Delta Correlation}}
		\EndIf
		\If{$\Delta \rho_i \leq R_{delta}$ $\forall i \in \left[n - R_{epoch}\times R_{gap}, n \right]$, $i \in R_{gap}\mathbb{Z}$}
		\State $N_{stop} \gets n$
		\State $Acc_{stop} \gets Acc_n$
		\State $Loss_{stop} \gets Loss_n$
		\State \Return $N_{stop}, Acc_{stop}, Loss_{stop}$
		\EndIf
		\EndFor
		\State \Return $N_{epoch}, Acc_{N_{epoch}}, Loss_{N_{epoch}}$
		
	\end{algorithmic}
	
\end{algorithm}

The Gap Rule is derived from the empirical observation of topological stabilization. Training stops when the Ricci Correlation is observed to fluctuate by no more than $R_{delta}$ over $R_{epoch}$ intervals of size $R_{gap}$. This stabilization behavior is formally defined as follows:

\begin{definition}[Gap Rule]

    We stop the training if there exist two integers $R_{gap}$ and $R_{epoch}$ and an integer $N_{stop}$ such that for all $n$ that belongs to the interval $\left[N_{stop} - R_{epoch}\times R_{gap}, N_{stop} \right] $ and $n \% R_{gap} = 0$, the difference between the Ricci Correlations $\Delta \rho_{n/R_{gap}}$ remains under a real parameter $R_{delta}\in\mathbb{R}$ for $R_{epoch}$ intervals of size $R_{gap}$:

    \begin{align*}
        \label{eq:Gap Rule}
        \exists\, R_{\text{delta}} & \in\mathbb{R}, R_{\text{gap}}, R_{\text{epoch}} \in \mathbb{N}^2, N_{\text{stop}} \in \mathbb{N} \; \text{s.t.}\\
        &\forall n \in \left[N_{\text{stop}} - R_{\text{epoch}}\times R_{\text{gap}}, N_{\text{stop}} \right] : \\ 
        &\vert\Delta\rho_{n/R_{gap}}\vert = \vert \rho_{n+R_{\text{gap}}} - \rho_{n} \vert \leq R_{\text{delta}}, \quad R_{\text{gap}} \mid n.
    \end{align*}
    
\end{definition}

As equation \eqref{eq:Ricci Correlation complete} shows, the Ricci Correlation depends only upon the vectors $(\eta_n)_{n\in\mathbb{N}}$ and $(Ric(g_n))_{n\in\mathbb{N}}$. If the Ricci Correlation stabilizes, these two vectors stabilize as well. This claim is supported by the stabilization of the weight parameters $\theta_n$ during convergence of the neural network, as shown by \cite{an2024convergencestochasticgradientdescent, mertikopoulos2020sureconvergencestochasticgradient, weissmann2025sureconvergenceratesstochastic}. This stabilization of the Ricci Correlation is interpreted as  a stabilization of the metric tensors and Ricci curvature tensors, indicating a reduction in the rate of change of the feature manifolds through the epochs.

The implementation of the Gap Rule is presented in Algorithm \ref{alg:Algo Gap Rule}. The activation matrix at epoch $n$ is denoted by $activations_n = (a_n^l)_{l\in \llbracket1,L\rrbracket}$, with a size of $\mathbb{R}^{N_{sample} \times N_L}$, where $N_L = \sum_{l=1}^L D_l$ and $D_l$ represents the number of neurons in layer $l$. The randomly sampled test dataset $X_{test\_sampled}$ is utilized with a cardinality of $N_{sample}$ to compute these activation values.

\section{Experimental Results}\label{experimental}

The primary aim of our experimental analysis is to validate that the stabilization of the Ricci Correlation through the training iterations indicates an optimal stopping point of NN training. The Ricci Flow process within feature manifolds is illustrated over the training epochs, the performance of the proposed Gap Rule is benchmarked against established early stopping criteria and the criterion is evaluated for different parameter settings. Experimental data is available on \url{https://github.com/AlexandreCaro/Ricci_Correlation}.

The Gap Rule criterion is evaluated on well-known benchmark datasets using Convolutional Neural Network (CNN) architectures. For the MNIST and Fashion-MNIST~\cite{xiao17fashionmnist} datasets, a CNN architecture was employed consisting of two blocks of a 2D Convolutional layer followed by a Max Pooling layer, as described in~\cite{lecun98}. The activation functions utilized in these layers were ReLU functions~\cite{Nair2010}. These blocks were followed by a dropout layer~\cite{dropoutJMLR} and a dense layer with 10 neurons using a softmax activation function. The criterion is also evaluated on the CIFAR-10 dataset~\cite{Krizhevsky2009} using three convolutional blocks based on the same principles as the previous architecture. In this case, Batch Normalization layers~\cite{ioffe2015batchnormalizationacceleratingdeep} were featured in each block to increase accuracy, followed by a dense fully-connected Feed-Forward layer at the end of the network. The performance of the different stopping criteria was compared using identical CNN architectures for the respective datasets.

Our experiments were conducted by using the Keras \cite{chollet2015keras} framework. We conducted experiments using a GPU NVIDIA Titan X with 12 GiB VRAM. The CPU computations were performed with 16 CPUs of type Intel Core i7-10700K 3.80GHz. The ADAM optimizer~\cite{kingma2017adammethodstochasticoptimization} was employed for the training of the models with learning rate $lr=0.001$, with parameter values $\beta_1=0.9$, $\beta_2=0.999$ and batch size equal to $128$. The weight initialization algorithm used for Convolutional layers and dense layers is the standard one of Keras, the Glorot Uniform \cite{Glorot2010UnderstandingTD} algorithm. For the construction of the $k$-NN graphs, required by the topological criterion, the number of neighbors was set to $k=30$. The computations of the Ricci Correlation were entirely implemented on CPU while the training of the model was done on the GPU.

\subsection{Topological Stabilization of Ricci Correlation}\label{subsec:topological_stabilization}

The behavior of the Ricci Correlation was analyzed to validate its effectiveness as stopping criterion. The proposed Gap Rule criterion uses the parameters $R_{epoch}=4$, $R_{delta}=0.05$, and $R_{gap}=10$. These reference parameters were selected based on the trade-off between computational efficiency and metric quality. A sampling rate of $N_{sample}=10\%$ was utilized for the calculation of the Ricci Correlation at each interval, because it is an adequate middle ground between sampling quality and computational cost. We show in the Parameter Analysis subsection \ref{parameter analysis} on tables \ref{tab:Parameter Analysis MNIST}, \ref{tab:Parameter Analysis Fashion-MNIST} and \ref{tab:Parameter Analysis CIFAR10} that the most sensitive parameter is the $R_{delta}$, because it is the one determining the degree of stabilization that the Ricci Correlation has to attain before stopping the training. 

The evolution of the Ricci Correlation for the MNIST dataset is presented in Figure~\ref{fig:Ricci_Corr_delta_corr_pval_MNIST}(a). A stabilization pattern of Ricci Correlation metric is observed since the metric exhibits a dynamic behavior during the initial training epochs, corresponding to significant topological transformations, before settling into a steady state. This stabilization is further quantified by the Delta Correlation ($\Delta\rho$), shown in Figure~\ref{fig:Ricci_Corr_delta_corr_pval_MNIST}(b) which stabilizes towards zero as training progresses.

The relationship between this topological behavior and the stopping criterion is explicitly illustrated in the Figures \ref{fig:Ricci_Corr_delta_corr_pval_MNIST}(a) and \ref{fig:Ricci_Corr_delta_corr_pval_MNIST}(b). The red curves denote the values of the Ricci Correlation and Delta Correlation prior to the stopping epoch ($N_{stop}$) determined by the Gap Rule. The blue curves represent the evolution of these metrics after the training was indicated to be stopped. It is observed that the Gap Rule triggers the stopping of training process at epoch 70, precisely when the topological variations fall below the threshold $R_{delta}$ for the specified duration $R_{epoch}$.

Crucially, this topological stabilization coincides with the minimization of the p-value associated with the Ricci Correlation, as depicted in the Figure~\ref{fig:Ricci_Corr_delta_corr_pval_MNIST}(c). The attainment of minimal p-values serves as statistical confirmation that the observed correlation is significant. Empirically, this stabilization point aligns with the region where validation loss is minimized, suggesting that the Gap Rule effectively acts as a topological detector for overfitting, halting training before the model begins to memorize the training data.

The same behavior of the Ricci Correlation, Delta Correlation and P-value can be observed on the Fashion-MNIST dataset. The Gap Rule makes the training stop at epoch 50, because as can be seen on Figures \ref{fig:Ricci_Corr_delta_corr_pval_Fashion-MNIST}(a) and \ref{fig:Ricci_Corr_delta_corr_pval_Fashion-MNIST}(b), the Ricci Correlation stabilizes as soon as optimal levels of validation accuracy and validation loss have been achieved. The P-value on Figure \ref{fig:Ricci_Corr_delta_corr_pval_Fashion-MNIST}(c) corroborates those findings by showing that a stabilized Ricci Correlation is accompanied by a minimized p-value.

These findings are corroborated by experiments on the more complex dataset CIFAR-10. Figures \ref{fig:Ricci_Corr_delta_corr_pval_CIFAR-10}(a), \ref{fig:Ricci_Corr_delta_corr_pval_CIFAR-10}(b) and \ref{fig:Ricci_Corr_delta_corr_pval_CIFAR-10}(c) illustrate the same behaviors where a dynamic transition phase is followed by a stabilization phase. Although the stabilization process is slower due to the higher ambient dimension and complexity of CIFAR-10, the Gap Rule successfully identifies the optimal stopping point using the aforementioned set of parameters.

\subsection{Sampling Size Analysis}\label{sampling}

\begin{table*}[h!]
    \caption{Comparison of Different stopping criteria for the MNIST dataset}
    \label{tab:stopping_criteria MNIST}
    \centering
    \begin{tabular}{lcccccr}
        \toprule
        \textbf{Stopping criterion}  & \textbf{Accuracy}(\%) & \textbf{Loss} & \textbf{Epoch stop} & \textbf{Training time(s)} \\
        \midrule
        Early Stopping & $99.27 \pm 0.04$ & $0.03216 \pm 0.0018$ & $63.7 \pm 9.81$ & $65.89\pm9.73$\\
        CDSC & $99.25 \pm 0.06$ & $0.03179 \pm 0.0015$ & $58.07 \pm 3.07$ & $60.98\pm3.20$ \\
        Gap Rule & \textbf{$99.28\pm0.05$} & \textbf{$0.0327\pm 0.0026$} & \textbf{$71.00\pm16.40$} & $99.77\pm22.71$\\

        \bottomrule
    \end{tabular}
\end{table*}

\begin{table*}[h!]
    \caption{Comparison of Different stopping criteria for the Fashion-MNIST dataset}
    \label{tab:stopping_criteria fMNIST}
    \centering
    \begin{tabular}{lcccccr}
        \toprule
        \textbf{Stopping criterion} & \textbf{Accuracy(\%)} & \textbf{Loss} & \textbf{Epoch stop} & \textbf{Training Time(s)} \\
        \midrule
        Early Stopping & $91.99\pm0.22$ & $0.23277\pm0.0050$ & $94.03\pm11.86$ & $95.59\pm11.70$ \\
        CDSC & $91.89\pm0.19$ & $0.23366\pm0.0046$ & $79.13\pm5.82$ & $82.63\pm5.57$ \\
        Gap Rule & $91.81\pm0.21$& $0.23289\pm0.0048$& $56.00\pm6.63$ & $73.30\pm 7.47$\\
        \bottomrule
    \end{tabular}
\end{table*}

\begin{table*}[h!]
    \caption{Comparison of Different stopping criteria for the CIFAR10 dataset}
    \label{tab:stopping_criteria CIFAR10}
    \centering
    \begin{tabular}{lcccccr}
        \toprule
        \textbf{stopping criterion} & \textbf{Accuracy(\%)} & \textbf{Loss} & \textbf{Epoch stop} & \textbf{Training Time(s)} \\
        \midrule
        Early Stopping & $86.54\pm0.98$ & $0.45567\pm0.0389$ & $95.07\pm16.14$ & $309.09\pm50.54$ \\
        CDSC & $86.23\pm0.96$ & $0.45326\pm0.0368$ & $73.26\pm5.42$ & $244.14\pm 17.00$ \\
        Gap Rule & $85.46\pm0.96$ & $0.46212\pm0.029$ & $51.67\pm12.67$ & $230.09\pm50.13$ \\
        \bottomrule
    \end{tabular}
\end{table*}

\begin{figure*}[h!]
	\centering
	\includegraphics[width=1\linewidth]{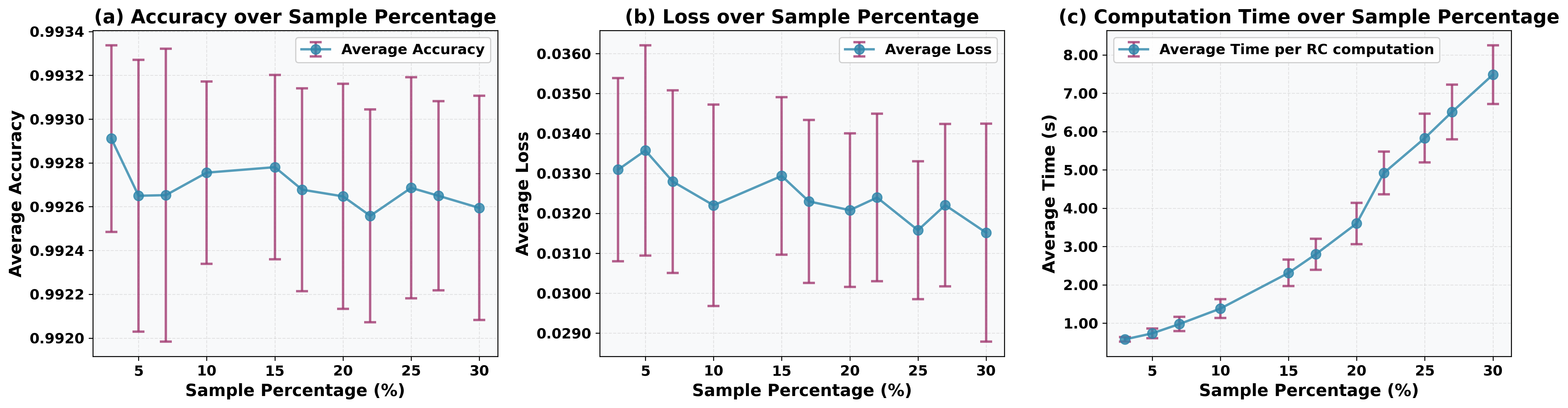}
	\caption{Evolution of the (a) Validation Accuracy, (b) Validation Loss and (c) Time per Ricci Correlation (RC) computation for the reference set of Parameters ($R_{epoch}=4, R_{delta}=0.05, R_{gap}=10$) in the MNIST dataset. The efficiency of the stopping does not vary substantially with respect to the sampling percentage of $X_{test}$ but the computation time increases substantially with the percentage taken.}
	\label{fig:Val_Acc_Val_loss_Time_global_MNIST}
\end{figure*}

\begin{figure*}[h!]
	\centering
	\includegraphics[width=1\linewidth]{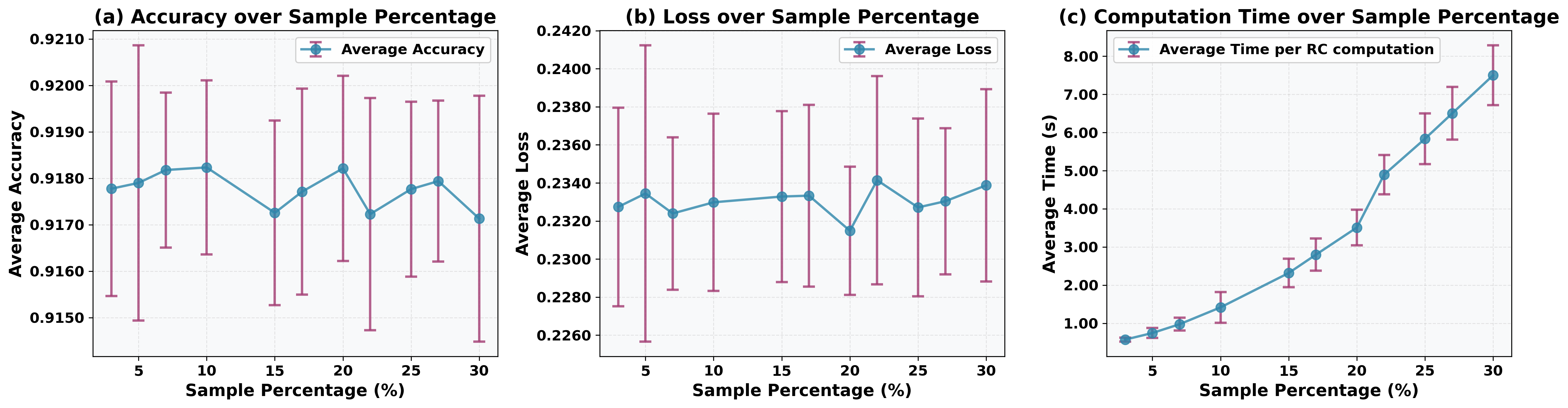}
	\caption{Evolution of the (a) Validation Accuracy, (b) Validation Loss and (c) Time per Ricci Correlation (RC) computation for the reference set of Parameters ($R_{epoch}=4, R_{delta}=0.05, R_{gap}=10$) in the Fashion-MNIST dataset. The efficiency of the stopping does not vary substantially with respect to the sampling percentage of $X_{test}$ but the computation time increases substantially with the percentage taken.}
	\label{fig:Val_Acc_Val_loss_Time_global_Fashion-MNIST}
\end{figure*}

\begin{figure*}[h!]
	\centering
	\includegraphics[width=1\linewidth]{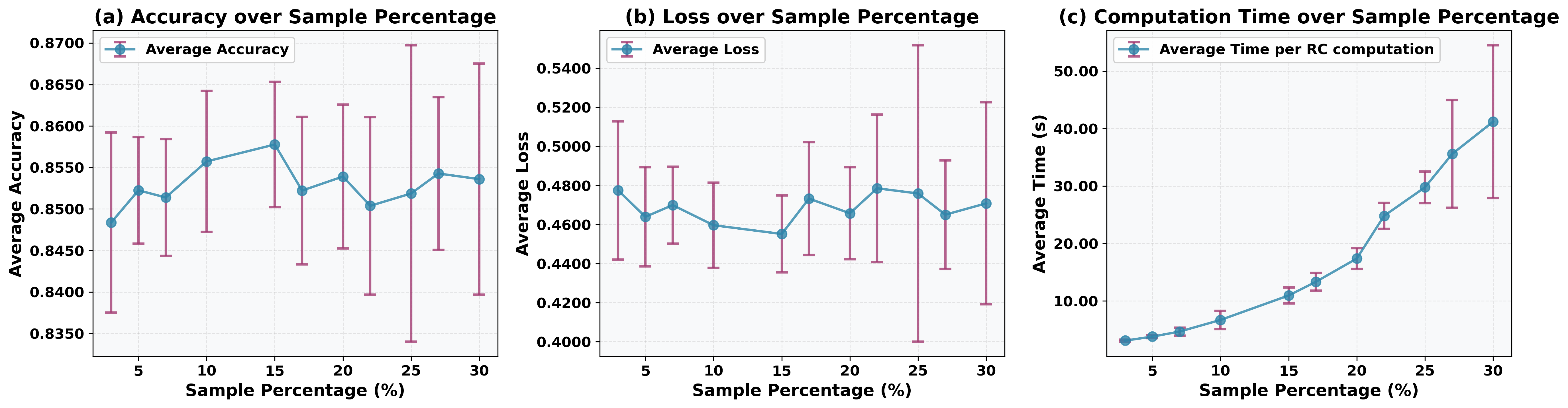}
	\caption{Evolution of the (a) Validation Accuracy, (b) Validation Loss and (c) Ricci Correlation (RC) computation time for the reference set of Parameters ($R_{epoch}=4, R_{delta}=0.05, R_{gap}=10$) in the CIFAR-10 dataset over the sampling percentage. As before, the sampling percentage does not influence considerably the accuracy and loss attained but influences the computation time of the Ricci Correlation.}
	\label{fig:Val_Acc_Val_loss_Time_global_CIFAR-10}
\end{figure*}

This section evaluates the impact of the sampling size parameter $N_{sample}$ of the Gap Rule criterion for the MNIST, Fashion-MNIST and CIFAR-10 datasets. The aforementioned reference set of parameters ($R_{epoch}=4, R_{delta}=0.05, R_{gap}=10$) is used as to visualize the evolution of the validation accuracy, validation loss and computation time and measure the trade-off between computational efficiency and the quality of the proposed stopping criterion.

To have statistically robust results, each experiment is conducted independently $30$ times. The results for the MNIST dataset are presented in Figures \ref{fig:Val_Acc_Val_loss_Time_global_MNIST}(a), \ref{fig:Val_Acc_Val_loss_Time_global_MNIST}(b) and \ref{fig:Val_Acc_Val_loss_Time_global_MNIST}(c), where the x-axis corresponds to the percentage of the test set used to compute the Ricci Correlation at each evaluation interval.

The experimental results indicate a clear trade-off. While larger sampling sizes provide a more precise estimation of the topological manifold, they incur a higher computational cost. As shown in the Figures ~\ref{fig:Val_Acc_Val_loss_Time_global_MNIST}(a), \ref{fig:Val_Acc_Val_loss_Time_global_MNIST}(c), a sampling rate of $10\%$ (corresponding to $1.000$ test points) offers an optimal balance. At this threshold, the method achieves validation accuracy and loss values comparable to using a larger portion of test set, while significantly reducing the computation time per Ricci Correlation computation.

This observation is consistent across datasets. In Figures \ref{fig:Val_Acc_Val_loss_Time_global_Fashion-MNIST}(a), \ref{fig:Val_Acc_Val_loss_Time_global_Fashion-MNIST}(b) and \ref{fig:Val_Acc_Val_loss_Time_global_Fashion-MNIST}(c) associated to the Fashion-MNIST dataset, the same behavior appears. On Figures \ref{fig:Val_Acc_Val_loss_Time_global_CIFAR-10}(a), \ref{fig:Val_Acc_Val_loss_Time_global_CIFAR-10}(b), and \ref{fig:Val_Acc_Val_loss_Time_global_CIFAR-10}(c) are presented the corresponding metrics for the CIFAR-10 dataset. A similar behavior as in the MNIST and Fashion-MNIST results appears, where the $10\%$ sampling rate proves to be sufficient for robust performance. Consequently, $N_{sample}=10\%$ is adopted as the standard configuration for the Gap Rule, ensuring efficient computation without a decrease of the reliability of the topological stopping criterion.

\begin{table*}[h!]
    \caption{Parameter analysis of the Gap Rule for the MNIST dataset.}
    \label{tab:Parameter Analysis MNIST}
    \centering
    \begin{tabular}{c|c|c|c|c|c}
    \hline
     $R_{delta}$ & $R_{epoch}$ & $R_{gap}$ & $Acc_{stop}(\%)$ & $Loss_{stop}$ & $N_{stop}$ \\ \hline

     0.02 & 4 & 10 & $99.29\pm0.049$ & $0.0358\pm0.0047$ & $119.33\pm63.60$ \\ \hline 
     
     0.02 & 10 & 4 & $99.28\pm0.055$ & $0.0349\pm0.003$ & $105.6\pm49.59$ \\ \hline
     
     0.02 & 2 & 20 & $99.29\pm0.03$ & $0.0351\pm0.0025$ & $109.33\pm26.69$\\ \hline
     
     0.02 & 20 & 2 & $99.29\pm0.05$ & $0.0338\pm0.0033$ & $105.67\pm53.71$\\ \hline 
     
     0.03 & 4 & 10 & $99.27\pm0.035$ & $0.0334\pm0.0024$ & $84.0\pm21.22$ \\ \hline

     0.03 & 10 & 4 & $99.28\pm0.052$ & $0.0328\pm0.0018$ & $82.0\pm30.42$   \\ \hline 
     
     0.03 & 2 & 20 & $99.29\pm0.035$ & $0.0348\pm0.0021$ & $104.0\pm31.58$ \\ \hline
     
     0.03 & 20 & 2 & $99.28\pm0.057$ & $0.0346\pm0.0334$ & $107.53\pm59.43$ \\ \hline
     
     0.04 & 4 & 10 & $99.27\pm0.048$ & $0.0335\pm0.0017$ & $76.0\pm14.74$ \\ \hline
     
     0.04 & 10 & 4 & $99.27\pm0.051$ & $0.0329\pm0.0024$ & $77.46\pm36.05$ \\ \hline 

     0.04 & 2 & 20 & $99.28\pm0.04$ & $0.0336\pm0.0023$ & $81.33\pm18.57$  \\ \hline 

     0.04 & 20 & 2 & $99.28\pm0.044$ & $0.0319\pm0.0022$ & $72.13\pm23.05$ \\ \hline
     
     \textbf{0.05} & \textbf{4} & \textbf{10} & $\mathbf{99.28\pm0.047}$ & $\mathbf{0.0327\pm0.0026}$ & $\mathbf{71.0\pm16.40}$ \\ \hline
     
     0.05 & 10 & 4 & $99.27\pm0.043$ & $0.0324\pm0.0024$ & $63.6\pm13.08$ \\ \hline 
     
     0.05 & 2 & 20 & $99.28\pm0.043$ & $0.0331\pm0.0022$ & $81.33\pm20.61$ \\ \hline 

     0.05 & 20 & 2 & $99.26\pm0.05$ & $0.0323\pm0.0023$ & $72.0\pm20.30$ \\ \hline
     
     0.06 & 4 & 10 & $99.26\pm0.059$ & $0.0322\pm0.018$ & $66.7\pm11.05$ \\ \hline
     
     0.06 & 10 & 4 & $99.25\pm0.045$ & $0.0322\pm0.0018$ & $64.4\pm15.67$ \\ \hline
     
     0.06 & 2 & 20 & $99.26\pm0.045$ & $0.0339\pm0.0017$ & $76.67\pm16.39$ \\ \hline 
     
     0.06 & 20 & 2 & $99.25\pm0.05$ & $0.0324\pm0.002$ & $67.73\pm21.40$  \\ \hline
     
     0.07 & 4 & 10 & $99.26\pm0.049$ & $0.0328\pm0.0018$ & $65.67\pm12.29$ \\ \hline
     
     0.07& 10 & 4 & $99.24\pm0.045$ & $0.03175\pm0.0018$ & $56.93\pm12.80$ \\ \hline 
     
     0.07 & 2 & 20 & $99.27\pm0.051$ & $0.0324\pm0.0025$ & $70.67\pm13.39$  \\ \hline 

     0.07 & 20 & 2 & $99.26\pm0.05$ & $0.0313\pm0.0013$ & $54.13\pm13.00$  \\ \hline 
    \end{tabular}

\end{table*}

\begin{table*}[h!]
    \caption{Parameter analysis of the Gap Rule for the Fashion-MNIST dataset}
    \label{tab:Parameter Analysis Fashion-MNIST}
    \centering
    \begin{tabular}{c|c|c|c|c|c}
    \hline
     $R_{delta}$ & $R_{epoch}$ & $R_{gap}$ & $Acc_{stop}(\%)$ & $Loss_{stop}$ & $N_{stop}$ \\ \hline
     0.02 & 4 & 10 & $91.94\pm0.216$ & $0.2335\pm0.0076$ & $75.67\pm32.11$ \\ \hline 
     0.02&  10 &  4 & $91.84\pm0.248$ & $0.2342\pm0.0068$ & $72.93\pm35.80$  \\ \hline 
     0.02 & 2 & 20 & $91.85\pm0.296$ & $0.2399\pm0.0089$ & $100\pm51.38$  \\ \hline 
     0.02 & 20 & 2 & $91.82\pm0.211$ & $0.2361\pm0.011$ & $73.4\pm56.04$ \\ \hline

     0.03 & 4 & 10 & $91.72\pm0.19$ & $0.2344\pm0.0045$ & $58.0\pm9.09$ \\ \hline
     0.03 & 10 & 4 & $91.67\pm0.246$ & $0.2349\pm0.0049$ & $48.0\pm5.46$ \\ \hline
     0.03 & 2 & 20 & $91.88\pm0.19 $ & $0.2339\pm0.0057$ & $76.0\pm22.15$   \\ \hline 
     0.03 & 20 & 2 & $91.68\pm0.19$ & $0.2351\pm0.0039$ & $46.6\pm6.04$  \\ \hline 
     
     0.04 & 4 & 10 & $91.79\pm0.19$ & $0.2331\pm0.0034$ & $53.33\pm5.96$ \\ \hline
     0.04 & 10 & 4 & $91.67\pm0.239$ & $0.2338\pm0.0055$ & $45.6\pm3.94$  \\ \hline 
     0.04 & 2 & 20 & $91.86\pm0.23$ & $0.2320\pm0.0048$ & $62.67\pm8.53$  \\ \hline 
     0.04 & 20 & 2 & $91.62\pm0.23$ & $0.2357\pm0.0045$ & $43.73\pm3.0$ \\ \hline

     \textbf{0.05} & \textbf{4} & \textbf{10} & $\mathbf{91.81 \pm 0.21}$ & $\mathbf{0.23289 \pm 0.0048}$ & $\mathbf{56.00 \pm 6.63}$ \\ \hline
     0.05 & 10 & 4 & $91.72\pm0.21$ & $0.2334\pm0.0046$ & $44.53\pm3.05$ \\ \hline 
     0.05 & 2 & 20 & $91.80\pm0.18$ & $0.2327\pm0.0045$ & $59.33\pm3.59$   \\ \hline 
     0.05 & 20 & 2 & $91.64\pm0.17$ & $0.2352\pm0.0044$ & $43.13\pm3.37$  \\ \hline
     
     0.06 & 4 & 10 & $91.73\pm0.21$ & $0.2334\pm0.0040$ & $49.0\pm3.95$ \\ \hline
     0.06 & 10 & 4 & $91.61\pm0.21$ & $0.2354\pm0.0043$ & $43.73\pm1.00$  \\ \hline 
     \textit{0.06} & \textit{2} & \textit{20} & $\mathit{91.89\pm0.16}$ & $\mathit{0.2310\pm0.0035}$ & $\mathit{60.0\pm1.0}$  \\ \hline 
     0.06 & 20 & 2 & $91.65\pm0.18$ & $0.2342\pm0.0033$ & $42.2\pm0.79$  \\ \hline

     0.07 & 4 & 10 & $91.71\pm0.2$ & $0.2339\pm0.0044$ & $49.67\pm3.14$ \\ \hline
     0.07 & 10 & 4 & $91.56\pm0.20$ & $0.2361\pm0.0047$ & $43.73\pm1.0$ \\ \hline
     0.07 & 2 & 20 & $91.81\pm0.18$ & $0.2327\pm0.0039$ & $59.33\pm3.59$ \\ \hline 
     0.07 & 20 & 2 & $91.65\pm0.19$ & $0.2343\pm0.0035$ & $41.86\pm0.89$ \\ \hline
     
    \end{tabular}

\end{table*}

\begin{table*}[h!]
    \caption{Parameter analysis of the Gap Rule for the CIFAR-10 dataset. The reference set of parameters is in bold characters. The best set of parameters is in italic.}
    \label{tab:Parameter Analysis CIFAR10}
    \centering
    \begin{tabular}{c|c|c|c|c|c}
    \hline
     $R_{delta}$ & $R_{epoch}$ & $R_{gap}$ & $Acc_{stop}(\%)$ & $Loss_{stop}$ & $N_{stop}$ \\ \hline
     
     0.02 & 4 & 10 & $86.67\pm0.84$ & $0.4521\pm0.025$ & $102.67\pm45.52$  \\ \hline
     0.02&  10 & 4 & $87.04\pm0.84$ & $0.4508\pm0.0216$ & $143.72\pm70.55$  \\ \hline 
     0.02 &  2 &  20& $86.89\pm0.86$ & $0.4537\pm0.029$ & $129.27\pm53.88$  \\ \hline 
     0.02 & 20 & 2 & $87.12\pm1.1$ & $0.4515\pm0.016$ & $163.44\pm75.50$ 	 \\ \hline
     \textit{0.03} & \textit{4} & \textit{10} & $\mathit{86.14\pm1.00}$ & $\mathit{0.4562\pm0.026}$ & $\mathit{73.67\pm23.59}$  \\ \hline 
     0.03 & 10 & 4 & $85.56\pm1.02$ & $0.4647\pm0.027$ & $59.73\pm29.04$  \\ \hline
     0.03 & 2 & 20 & $86.67\pm0.53$ & $0.4500\pm0.017$ & $95.33\pm18.39$   \\ \hline 
     0.03 & 20 & 2 & $86.34\pm1.00$ & $0.4497\pm0.028$ & $79.0\pm25.18$   \\ \hline 
     0.04 & 4 & 10 & $85.44\pm1.16$ & $0.4675\pm0.032$ & $60.0\pm21.44$  \\ \hline
     0.04 & 10 & 4 & $85.10\pm0.79$ & $0.4688\pm0.0234$ & $44.53\pm8.11$  \\ \hline 
     0.04 & 2 & 20 & $86.05\pm0.63$ & $0.4587\pm0.029$ & $72.67\pm14.12$  \\ \hline 
     0.04 & 20 & 2 & $85.26\pm1.16$ & $0.4751\pm0.046$ & $63.46\pm33.37$  \\ \hline
     \textbf{0.05} & \textbf{4} & \textbf{10} & $\mathbf{85.46 \pm 0.96}$ & $\mathbf{0.4621 \pm 0.029}$ & $\mathbf{51.67 \pm 12.67}$  \\ \hline
     0.05& 10 & 4 & $85.21\pm0.69$ & $0.4661\pm0.022$ & $44.0\pm8.26$ \\ \hline 
     0.05& 2 & 20 & $85.80\pm0.74$ & $0.4558\pm0.0239$ & $60.0\pm14.60$   \\ \hline 
     0.05 & 20 & 2 & $84.85\pm1.10$ & $0.4776\pm0.0389$ & $43.0\pm7.96$ \\ \hline
     0.06 & 4 & 10 & $85.09\pm0.86$ & $0.4655\pm0.0321$ & $42.0\pm4.0$ \\ \hline
     0.06 & 10 & 4 & $84.76\pm0.90$ & $0.4757\pm0.033$ & $41.6\pm1.95$ \\ \hline 
     0.06 & 2 & 20 & $85.35\pm0.89$ & $0.4675\pm0.024$ & $54.0\pm18.0$ \\ \hline 
     0.06 & 20 & 2 & $84.86\pm1.65$ & $0.4774\pm0.0569$ & $42.73\pm7.20$  \\ \hline
     0.07 & 4 & 10 & $84.93\pm0.80$ & $0.4722\pm0.0286$ & $42.67\pm5.12$  \\ \hline
     0.07 & 10 & 4 & $85.18\pm0.74$ & $0.4636\pm0.027$ & $42.14\pm5.28$  \\ \hline
     0.07 & 2 & 20 & $85.43\pm0.93$ & $0.4640\pm0.0298$ & $52.67\pm12.09$  \\ \hline 
     0.07 & 20 & 2 & $84.69\pm1.09$ & $0.4821\pm0.038$ & $40.67\pm0.94$ \\ \hline

    \end{tabular}

\end{table*}
    
\subsection{Comparison Between Different Stopping Criteria}

We continue with the comparison of the proposed methodology with other stopping criteria; the classical Early Stopping criterion~\cite{EarlyStopping2012} and the state-of-the-art Correlation-Driven Stopping Criterion (CDSC)~\cite{CDSC}. The comparative analysis was conducted across the MNIST, Fashion-MNIST, and CIFAR-10 datasets. For the CDSC method, the parameter values $\omega=35, \mu=0.4$ and $\lambda=10$ are selected following the setup in \cite{CDSC}. Similarly, the Early Stopping criterion utilized a patience of $p=26$, which was determined to be the optimal setting in the same study. The proposed Gap Rule criterion utilizes the same reference parameter values $R_{epoch}=4, R_{delta}=0.05, R_{gap}=10$ as before. A sampling rate of $N_{sample}=10\%$ (approximately 1000 points) was maintained for all experiments. This approach was chosen to demonstrate the robustness and generalization capability of the criterion without the need for dataset-specific hyperparameter tuning.
 
Tables \ref{tab:stopping_criteria MNIST}, \ref{tab:stopping_criteria fMNIST} and \ref{tab:stopping_criteria CIFAR10} present the average values with their standard deviation obtained for four different metrics, the validation accuracy, the validation loss, the stopping epoch and the computation time, between the methods. Each experiment was repeated 30 times for each stopping criterion. Table~\ref{tab:stopping_criteria MNIST} presents the performance metrics for the MNIST dataset. The Gap Rule achieves a validation accuracy of $99.28 \pm 0.05\%$ and a loss of $0.0327 \pm 0.0026$, results that are effectively comparable to the compared methods. However, the proposed criterion stops the training process significantly later compared to the other methods.

Similar competitive performance is observed for the Fashion-MNIST dataset, as shown in Table~\ref{tab:stopping_criteria fMNIST}. The Gap Rule achieves an accuracy of $91.81 \pm 0.21\%$, which is comparable to the $91.99\%$ and $91.89\%$ achieved by Early Stopping and CDSC, respectively. In this case, the Gap Rule stopped training significantly earlier (average epoch $56.0$) compared to CDSC ($79.1$) and Early Stopping ($94.0$), demonstrating efficiency in identifying the topological stabilization point.

Finally, the results for the CIFAR-10 dataset, which is a more complex and higher dimensional dataset, are detailed in Table~\ref{tab:stopping_criteria CIFAR10}. Using the proposed parameter set, the Gap Rule achieves an accuracy of $85.46 \pm 0.96\%$. While this is slightly lower than the baselines ($86.23\%$ for CDSC and $86.54\%$ for Early Stopping), the method stops training substantially earlier, at epoch $51.67$ compared to $73.3$ and $95.1$ from the other methods. This behavior indicates that for complex manifolds, the threshold of $R_{delta}=0.05$ prioritizes the detection of the primary stabilization phase, potentially halting training before the ending phase, and minor asymptotic improvements in loss are realized. Nevertheless, the method remains competitive, offering a viable trade-off between computational efficiency and model performance using a unified parameter configuration.

The proposed Gap Rule yields validation accuracy and loss metrics that are comparable to the baselines, and it can be positively distinguished with the baseline in terms of computational efficiency and parameter robustness. The reference parameters give us validation accuracy and validation loss values comparable to the early Stopping and CDSC methods, while stopping training significantly earlier for the Gap rule on Fashion-MNIST and CIFAR-10 datasets. The parameter analysis on subsection \ref{parameter analysis} shows as well that the Gap Rule can potentially find better validation accuracy and validation loss values than baseline methods on Fashion-MNIST and CIFAR-10 datasets, as can be seen on tables \ref{tab:Parameter Analysis Fashion-MNIST} and \ref{tab:Parameter Analysis CIFAR10}. As observed in the Fashion-MNIST and CIFAR-10 experiments, the Gap Rule identifies the optimal stopping point significantly earlier in the proposed reference case, reducing the training process by approximately $40\%$ to $45\%$ in terms of epochs compared to the Early Stopping method. This reduction highlights the method's capability to distinguish between meaningful topological learning and the subsequent asymptotic phase of marginal gains, effectively preventing unnecessary resource consumption. Furthermore, it is notable that these competitive results were achieved using a reference parameter configuration whereas the benchmark methods relied on hyper-parameters specifically optimized for these architectures in prior literature.

\subsection{Parameter Analysis}\label{parameter analysis}

Here, we investigate the varying degree of efficiency of the Gap Rule by sampling the parameter space to evaluate the relative influence of the parameters. First, the threshold parameter $R_{delta}$ was evaluated to assess its impact on the validation accuracy $Acc_{stop}$, validation loss $Loss_{stop}$ and epoch stop $N_{stop}$. Subsequently, the temporal parameters $R_{epoch}$ and $R_{gap}$ were sampled while maintaining a constant product $R = R_{epoch} \times R_{gap} = 40$. This constraint was applied to evaluate different checking frequencies for a fixed total duration of stability. All the experiments were done for the same proportion $N_{sample}=10\%$ for the datasets MNIST, Fashion-MNIST and CIFAR-10. 

The experimental results, presented in Tables~\ref{tab:Parameter Analysis MNIST}, \ref{tab:Parameter Analysis Fashion-MNIST} and ~\ref{tab:Parameter Analysis CIFAR10}, indicate that $R_{delta}$ constitutes the most sensitive and critical parameter. As observed in the different tables, the transition from $R_{delta}=0.02$ to $0.07$ consistently reduces the stopping epoch ($N_{stop}$) while keeping the same configuration for the other parameters. Lower thresholds ($0.02$) force the model to wait for a near-perfect stabilization, often yielding diminishing returns in validation loss at the cost of significantly longer training. Conversely, higher values ($0.05 - 0.07$) successfully detect the primary stabilization phase, offering a favorable trade-off between efficiency and model performance. Acceptable values for validation loss and stopping epoch were frequently attained with these higher values of $R_{delta}$. Optimal values were obtained for the range (0.03-0.06) for $R_{delta}$. It can be noted that increasing $R_{delta}$ the variance of the stopping epochs decreased. That highlights that the stability and consistency in stopping decision can be enhanced with a less restrictive threshold value. 

Regarding the temporal parameters, it was observed that a configuration combining a lower $R_{gap}$ with a higher $R_{epoch}$ yields improved precision and consistency. Such configurations provide a more granular estimation of the topological evolution. This high-frequency checking reduces the variance of the stopping epoch, as the criterion is less likely to lose the optimal stopping window. However, this precision incurs a higher computational overhead. It is observed that the efficacy of the Gap Rule can be maintained even when a significantly smaller percentage of the test data was utilized, with a sample size $N_{sample} = 10\%$. A reference set of parameters was selected to present suitable trade-offs, although it was demonstrated that parameters could be fine-tuned for specific datasets. Overall, the most stable and reliable parameter configuration for $R_{epoch}$ and $R_{gap}$ is seen to be $R_{epoch}=4, R_{gap}=10$, that achieves an adequate tradeoff between computation time and precision.

\section{Discussion}

The Gap Rule provides unique insights into the topological evolution of the training process through the epochs, which is distinctive for a stopping criterion. The disentanglement process can be expressively visualized, which provides a complementary perspective on the training process. In this regard, it is not the same as the other stopping criteria, which only use the intrinsic behavior of the validation loss and/or training loss to stop the training. The Gap Rule addresses the black-box problem of NNs by making the training process clearer as Figures \ref{fig:Ricci_Corr_delta_corr_pval_MNIST}(a), \ref{fig:Ricci_Corr_delta_corr_pval_Fashion-MNIST}(a) and \ref{fig:Ricci_Corr_delta_corr_pval_CIFAR-10}(a) demonstrate.

Figures \ref{fig:Val_Acc_Val_loss_Time_global_MNIST}(c), \ref{fig:Val_Acc_Val_loss_Time_global_Fashion-MNIST}(c) and \ref{fig:Val_Acc_Val_loss_Time_global_CIFAR-10}(c) show that the sample percentage of test data taken to calculate the Ricci Correlation is an important parameter to select for the computation time of the method, with the minimum value that can be selected being equal to $N_{sample}=3\%$ and was compared up to $N_{sample}=30\%$. Stopping is ensured when the sampling percentage is above $3\%$ and the quality of the metrics evolves non-linearly over the sampling percentage, even if it was found that the best sampling percentage remains $10\%$ as an optimal tradeoff between computation time and accuracy. 

Through the epochs, the Ricci Correlation follows a very particular behavior. For every tested dataset, we observed that the Ricci Correlation behaves dynamically at the beginning, while it stabilizes towards the end of the training process and the beginning of the overfitting to the training data. The behavior of the Ricci Correlation can thus be described in two main phases.

The first phase, called the transition phase, appears when the Ricci Correlation begins to increase and evolve during the training process. The duration and intensity of this phase depends on the architectures and ambient dimensions of the datasets. The value of $R_{gap}$ has to be potentially fine-tuned to the NN architecture used because empirically, datasets with higher ambient dimension exhibit a slower evolution of their Ricci Correlation, thus a higher value of $R_{gap}$ for these datasets is advised. This first phase is correlated with a consistent decrease in the values of the p-value of the Ricci Correlation through the epochs of training as can be seen in Figures \ref{fig:Ricci_Corr_delta_corr_pval_MNIST}(c), \ref{fig:Ricci_Corr_delta_corr_pval_Fashion-MNIST}(c) and \ref{fig:Ricci_Corr_delta_corr_pval_CIFAR-10}(c). During the second phase, called the stabilization phase, the Ricci Correlation stabilizes to a positive value between -1 and 1, staying in the neighborhood of this value as can be perceived in Figures \ref{fig:Ricci_Corr_delta_corr_pval_MNIST}(a), \ref{fig:Ricci_Corr_delta_corr_pval_Fashion-MNIST}(a) and \ref{fig:Ricci_Corr_delta_corr_pval_CIFAR-10}(a). We hypothesize that the topological stabilization of the feature manifolds could be a result of the demonstrated stabilization of the iterates of the parameter weight matrix $\theta_n$ during SGD in neural networks shown previously by \cite{an2024convergencestochasticgradientdescent, mertikopoulos2020sureconvergencestochasticgradient, weissmann2025sureconvergenceratesstochastic}.

A Ricci Flow process through time in the feature manifolds has also been described in Section 4, which is shown by the behavior of the Ricci Correlation $\rho_n$ and Delta Correlation $\Delta \rho_n$ in the Figures  \ref{fig:Ricci_Corr_delta_corr_pval_MNIST}(a), \ref{fig:Ricci_Corr_delta_corr_pval_MNIST}(b), \ref{fig:Ricci_Corr_delta_corr_pval_Fashion-MNIST}(a), \ref{fig:Ricci_Corr_delta_corr_pval_Fashion-MNIST}(b), \ref{fig:Ricci_Corr_delta_corr_pval_CIFAR-10}(a) and \ref{fig:Ricci_Corr_delta_corr_pval_CIFAR-10}(b). We see on these figures that the Ricci Correlation, calculated with the Pearson Correlation between the difference of the geodesic distances $\eta_n$ and the Ricci curvature $Ric(g_n)$ as represented in equation \eqref{eq:Ricci_flow} has a remarkable behavior and stabilizes towards the end of training, while being very dynamic in the beginning and middle of the training process. This is an indicator of a Ricci Flow process through training time for the feature manifolds since it shows that the metric tensors and Ricci curvature tensors of the feature manifolds change together during training. It is important to emphasize that the stabilization of the Ricci Correlation shows as well that the two variables $\eta_n$ and $Ric(g_n)$ stabilize together concurrently, a claim supported by the stabilization of the parameter matrix $\theta_n$ during SGD towards a compact open subset shown by previous works \cite{an2024convergencestochasticgradientdescent}, \cite{mertikopoulos2020sureconvergencestochasticgradient} and \cite{weissmann2025sureconvergenceratesstochastic}.

Finally, we observe that the rapidity of the convergence of the training decreases with the ambient dimensionality of the dataset that we consider, as well as the degree of entanglement. This is because those datasets, like CIFAR10, where the ambient dimension is $32\times32\times3=3072$, have classes that are harder to disentangle, and because the high input dimensionality reduces the velocity in the training process  \cite{EntanglementID}. In fact, as the input dimension of CIFAR-10 is almost four times the dimension of MNIST and Fashion-MNIST, we can hypothesize that the disentanglement of the CIFAR-10 class manifolds is harder, which has been shown by \cite{EntanglementID}. This is why rapid changes are observed in the Delta Correlation $\Delta \rho$ of the Ricci Correlation for the MNIST dataset (Figure \ref{fig:Ricci_Corr_delta_corr_pval_MNIST}b) and slower ones are seen for the CIFAR-10 dataset (Figure \ref{fig:Ricci_Corr_delta_corr_pval_CIFAR-10}b).

\section{Conclusion}

Our analysis reveals that the improvement of the NN's capacity to distinguish between different class manifolds is mirrored by the evolution of the Ricci correlation through the epochs. In the beginning of the training process where most of the topological changes happen in the feature manifolds, the Ricci Correlation changes and consistently increases. Then in a second phase, the stabilization of the Ricci Correlation shows that the feature manifolds have stabilized their topological structure. From that stabilization of the Ricci Correlation, a new stopping criterion has been proposed, the Gap Rule, that makes the training stop when the Ricci Correlation has not varied by more than $R_{delta}$ for at least $R=R_{epoch}\times R_{gap}$ consecutive epochs. This behavior of the Ricci Correlation, dynamic at first and then stable, indicates a Ricci Flow process in the feature manifolds through training time. 

We have done a parameter analysis of the gap rule by a partial grid search to explore the different degrees of efficiency for the multiple combinations of parameter configurations. A reference set of parameters has been proposed for the Gap Rule that can be used for the three studied datasets. Despite these advances, the limitations of our work come from the computation time required to compute the Ricci Correlation when $N_{sample}$ is high, i.e., over $10\%$ of test data. In future work, we will focus on an optimized version of the method by finding new sampling strategies to identify the landmark points in the feature graphs. This would reduce the necessary percentage of points to compute the Ricci Correlation and reduce computational time and improve the Gap Rule's efficiency. The main practical benefit of our work is to visualize the topological evolution of the training process of a NN through a single scalar criterion, which improves the explainability of the functioning of AI models as well as providing a new NN early stopping criterion. Indeed, the stabilization of Ricci Correlation, which can be identified visually, and that the Gap Rule uses, is a way to see that the NN has attained its maximal learning potential.

\bibliographystyle{plain}
\bibliography{references}

\end{document}